\pdfoutput=1
\documentclass[letterpaper]{article} % DO NOT CHANGE THIS
\usepackage[preprint]{aaai2027}  % DO NOT CHANGE THIS
\usepackage[hyphens]{url}  % DO NOT CHANGE THIS
\usepackage{graphicx} % DO NOT CHANGE THIS
\usepackage{natbib}  % DO NOT CHANGE THIS AND DO NOT ADD ANY OPTIONS TO IT
\usepackage{caption} % DO NOT CHANGE THIS AND DO NOT ADD ANY OPTIONS TO IT
\usepackage{booktabs}
\usepackage{amsmath}
\usepackage{amssymb}
\usepackage{algorithm}
\usepackage{algorithmic}
\usepackage{tcolorbox}
\definecolor{promptborder}{HTML}{2C4A70}
\definecolor{promptbg}{HTML}{F7F9FC}
\definecolor{promptsub}{HTML}{4A5568}
\definecolor{linkblue}{HTML}{0B5ED7}
\usepackage[colorlinks=true,linkcolor=promptborder,citecolor=promptborder,urlcolor=linkblue]{hyperref}

\title{Structural-Content Decoupled Graph Neural Network for Efficient Web Agent World Modeling}
\author{
    Jiayuan Zhang\textsuperscript{\rm 1},
    Zhangcheng Wang\textsuperscript{\rm 2},
    Kaiquan Chen\textsuperscript{\rm 1},
    Juncheng Hu\textsuperscript{\rm 1},\\
    Zhenji Li\textsuperscript{\rm 1},
    Guotao Liang\textsuperscript{\rm 1},
    Rijie Zeng\textsuperscript{\rm 3},
    Jing Zhang\textsuperscript{\rm 1}\thanks{Corresponding author: Jing Zhang}
}
\affiliations{
    \textsuperscript{\rm 1}School of Software, Beihang University,
    \textsuperscript{\rm 2}ByteDance Inc.,
    \textsuperscript{\rm 3}Shanghai Jiao Tong University\\
    \{zhangjiayuan42, zhang\_jing\}@buaa.edu.cn
}

\begin{document}

\maketitle
\pagestyle{plain}

\begin{abstract}
A world model-based web agent enhances its action policy by anticipating action-induced webpage state changes. Recent large language model (LLM)-based world models adopt autoregressive generation to forecast webpage variations, incurring heavy per-action latency that limits multi-candidate lookahead during web interaction. We observe that scoring an action often depends more on \emph{which} Document Object Model (DOM) elements it will change or remove than on the exact content of the modified elements. In this paper, we reformulate web world modeling as node-level DOM mutation prediction. We decouple structure and content prediction using two heads of a single lightweight, action-conditioned graph neural network (GNN). A structural head labels each existing node as kept, modified, or deleted (\emph{which} elements change), and a parallel, non-autoregressive content head predicts the updated attributes of modified nodes (\emph{what} they become). Without language model fine-tuning, our GNN achieves a structural F1 of $0.843$ on RLVR-World, close to the $0.847$ achieved by a generative expert fine-tuned with reinforcement learning. On the same inputs, median latency per action is $16.1$\,ms for our GNN to locate changes and $2.92$\,s for the expert to generate edits, a roughly 180-fold difference. In a matched ablation with the same GNN backbone, separating change localization from attribute prediction raises mean full F1 from $0.591$ to $0.612$. These results show that separating change localization from content prediction enables web agents to efficiently compare multiple candidate actions. We release our code at \url{https://github.com/theignorantt/WebGNN}.
\end{abstract}

\section{Introduction}
\begin{figure}[!t]
\centering
\includegraphics[width=\columnwidth]{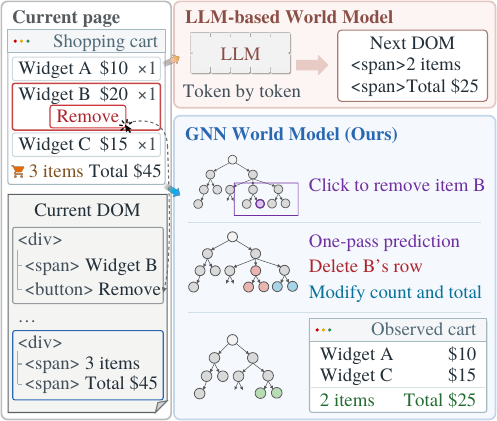}
\caption{The LLM-based world model shown here generates the next DOM token by token to predict the effect of removing item B. In one pass, our GNN labels each node in the current DOM as \emph{keep} (gray), \emph{modify} (blue), or \emph{delete} (red). The observed cart shows the new count and total in green.}
\label{fig:teaser}
\end{figure}

Autonomous web agents often have to choose among many possible actions on a page. In model-based web navigation, an agent uses a \emph{world model} to anticipate how the page would change after each action and compare the likely outcomes before acting~\citep{gu2025is,ICLR2025_a0054803}.

Recent web world models use large language models (LLMs) to describe an action's likely outcome~\citep{ICLR2025_a0054803,gu2025is} or generate edits to the \emph{accessibility tree}, the browser's semantic view of the Document Object Model (DOM)~\citep{NEURIPS2025_b63a24a1}. When a click affects only a few elements, the list of edits can be much shorter than the resulting tree. Even so, for every candidate action the LLM must locate the affected elements and describe the changes token by token. The cost of repeating this process matters most when an agent has many plausible actions to compare. On a long results page, for example, it may have time to examine only a few of the available links.

An agent can often narrow its choices before it knows the exact outcome of an action. Consider the shopping cart in Figure~\ref{fig:teaser}. Each row has a button labeled \emph{Remove}. To remove item B, the agent needs to know which row each button would delete. It can choose the right button without having to predict the new total. To enable an option, however, the agent may also need to know whether a checkbox will be checked after the click.

This distinction between \emph{which} elements change and \emph{what} they become motivates our formulation of web world modeling as \emph{node-level DOM mutation prediction}. In the cart, the DOM links each button to its row. More generally, the relationships between elements help predict how an action on one element affects others on the page. We use an action-conditioned graph neural network (GNN) to learn these interactions. Given the current page and a candidate action, its structural head labels each existing node as kept, modified, or deleted. A parallel content head uses the same node representations to predict the updated attributes of modified elements. The agent thus receives both predictions in a single forward pass for each candidate action.

We evaluated the GNN on tasks held out from the RLVR-World training set. On transitions that modified or deleted an existing node, it localized those changes with an F1 of $0.879$, compared with $0.778$ for a fine-tuned language model. Predicting which elements would change for 25 candidate clicks on the same page took a median of $134$\,ms in total. On MiniWoB++, an agent used the predicted effects of each click to choose its next action. On Mind2Web, we trained a separate GNN to rank elements and gave each of three LLMs the ten highest-ranked candidates. On new tasks from familiar websites, this improved selection accuracy by up to eight percentage points over the full list.

Our contributions are as follows.
\begin{itemize}
    \item We formulate web world modeling as two prediction tasks that share a single GNN. With the same architecture and training budget, predicting node labels and updated attributes separately yields more accurate DOM edits than direct next-state prediction.
    \item We show that attention and graph message passing both improve node classification over independent predictions. The GNN is more accurate with the original DOM edges than with randomly rewired edges, even when each node retains the same number of edges of each type.
    \item We show how an agent can use predicted changes to choose its next click. For element selection, filtering helps most when the GNN retains the target much more often than the LLM selects it from the full list.
\end{itemize}

\section{Related Work}
\label{sec:related}

\paragraph{Web agents and world models.}
Web agents use instruction following~\citep{NEURIPS2022_b1efde53} and step-by-step reasoning~\citep{Wei_2022} to choose actions~\citep{yao2023react,ICLR2024_e91bf7df}. Some agents navigate by reading page text~\citep{nakano2022webgptbrowserassistedquestionansweringhuman,DBLP:conf/kdd/LaiLIYCSYZZD024}, while others use screenshots to locate controls~\citep{DBLP:conf/acl/ChengSCX0Z024,Hong_2024_CVPR,ICLR2025_4ca0e369} and interact with websites~\citep{zheng2024icml-gpt4v,DBLP:conf/acl/HeYM0D0L024}. Researchers evaluate these agents on controlled browser tasks~\citep{DBLP:conf/icml/ShiKFHL17,liu2018workflow,Yao_2022}, demonstrations from real websites~\citep{Deng_2023,lu2024icml-weblinx}, and interactive web environments~\citep{ICLR2024_4410c071,DBLP:conf/acl/KohLJDLHNZSF24,drouin2024icml-workarena}. Broader benchmarks also test agents across applications~\citep{Xie_2024} and environments~\citep{ICLR2024_e9df36b2}.

Web world models help an agent anticipate an action's effects by describing the state transition~\citep{ICLR2025_a0054803,zuo2026qwen} or simulating a likely outcome~\citep{gu2025is}. They also support reinforcement learning~\citep{DBLP:conf/emnlp/DingLWJCZAYSY26} and tree search~\citep{DBLP:conf/acl/GaoYYWZZS26}. Some models retrieve guidance from tutorials~\citep{ICLR2026_6057cd2b}, predict textual sketches~\citep{DBLP:conf/emnlp/CaoZZZHQSM26}, or generate renderable code~\citep{zheng2026codeworld}. Our closest baseline, RLVR-World~\citep{NEURIPS2025_b63a24a1}, generates a list of edits to the accessibility tree. We use observed edits to train a GNN to identify the affected elements and predict their updated attributes in parallel.

\paragraph{Structured world models.}
Outside the web, structured and latent-dynamics world models~\citep{Kipf2020Contrastive,Hafner2020Dream,hafner2025mastering} learn latent representations for physics or control. On a web page the DOM already supplies a graph, so we can train and evaluate the predicted changes at individual nodes.

\paragraph{Search and planning with world models.}
An LLM agent can plan by searching over sequences of reasoning steps or actions~\citep{Yao_2023,DBLP:conf/emnlp/HaoGMHWWH23,koh2025tree}. Process supervision provides scores for intermediate steps~\citep{ICLR2024_aca97732}, while a web world model lets the agent compare actions by imagining their outcomes~\citep{gu2025is}. The cost of evaluating each candidate limits how many actions a planner can consider. Our GNN can evaluate several clicks in a batch by sharing the page's text embeddings.

\paragraph{Graph neural networks and the DOM.}
Our GNN combines message passing~\citep{DBLP:conf/icml/GilmerSRVD17,kipf2017semisupervised,DBLP:conf/nips/HamiltonYL17,xu2018how} with attention~\citep{DBLP:conf/nips/VaswaniSPUJGKP17,veličković2018graph,brody2022how}. Relation-specific weights~\citep{DBLP:conf/esws/SchlichtkrullKB18} let the model distinguish messages from a node's parent, children, and siblings. A learned gate controls the contribution of each neighbor. We represent page changes as tree edits, as in source-code analysis~\citep{falleri2014fine,yin2018learning}.

Web agents already use the DOM to select action targets~\citep{jia2018domqnet} or prune a page for an LLM~\citep{Zhang_2026}. MarkupLM~\citep{DBLP:conf/acl/LiX0W22} pairs each token with the path from the DOM root to its node (XPath) for reading comprehension. WebFormer~\citep{Wang_2022} uses attention among neighboring DOM nodes and between HTML and text tokens to extract values such as a product's price. Both methods represent the current page. Our GNN also takes a candidate action and predicts which elements it would modify or delete, including those beyond its target. Visual changes confined to a canvas or WebGL surface may leave the DOM unchanged.
\section{Method}
\label{sec:method}
\begin{figure*}[t]
\centering
\includegraphics[width=\textwidth]{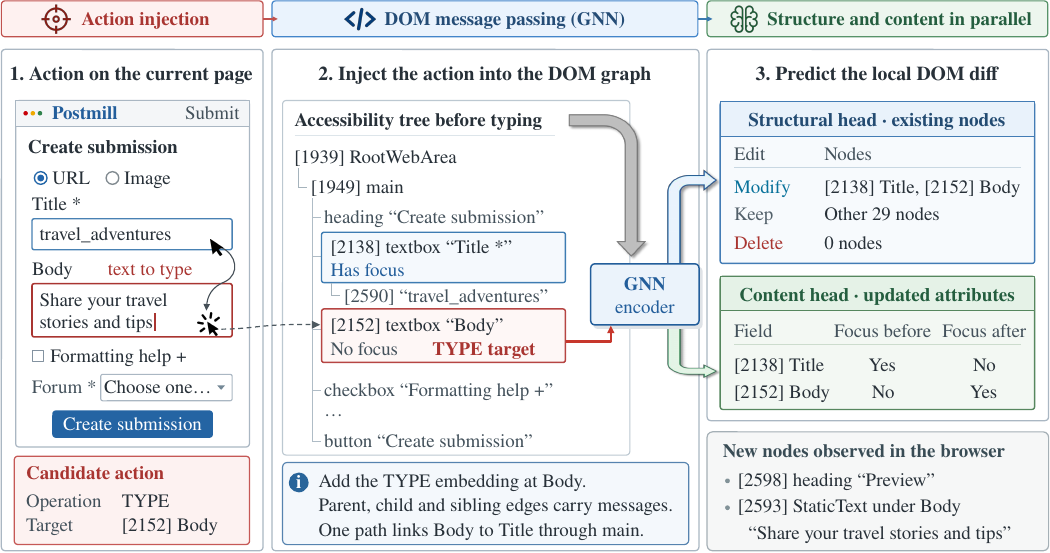}
\caption{Predicting the effects of typing into a form. On this RLVR-World transition, the agent types into the \emph{Body} field. The GNN injects the action at that node and passes messages along the DOM edges. Its structural head marks \emph{Title} and \emph{Body} as modified and keeps the other nodes. From the same node representations, the parallel content head predicts that \emph{Title} loses focus and \emph{Body} gains it. The browser also adds a \emph{Preview} heading and a text node under \emph{Body}.}
\label{fig:pipeline}
\end{figure*}

The form in Figure~\ref{fig:pipeline} illustrates how a single action can affect more than its target. When the agent types in \emph{Body}, that field gains focus and \emph{Title} loses it. The GNN must identify both fields and predict a different value of the same attribute for each.

\subsection{Problem Formulation}
\label{sec:method-formulation}
We build a graph $G=(V,E)$ from the current DOM or its accessibility tree. Each node $v\in V$ represents an element present before the action. A candidate action $a$ specifies the operation to perform and, when available, the target node $v_a$. Given $G$ and $a$, the structural head $W_\phi^{\mathrm{loc}}$ with parameters $\phi$ assigns one label to each input node.
\begin{equation}
    W_\phi^{\mathrm{loc}}(G,a)=(\hat y_v)_{v\in V}, \qquad
    \hat y_v\in\{\mathrm{keep},\mathrm{modify},\mathrm{delete}\}.
\label{eq:task}
\end{equation}
In parallel, the content head predicts the post-action accessibility attributes of each node. We use these values in the edit list only for nodes labeled \emph{modify}. Both heads operate on elements already present in $V$. The \emph{Preview} heading in Figure~\ref{fig:pipeline}, for instance, appears only after the action and has no input node to label. The model leaves the addition list empty, so any new entries count as missed additions in the full prediction.

We represent each node by a feature vector $x_v$. Its base features are a one-hot encoding of the tag or role, a $384$-dimensional MiniLM~\citep{NEURIPS2020_3f5ee243} embedding of the accessible name, and the node's depth in the tree. Two fields with the same role and name can still differ in state. The full input therefore includes accessibility states such as whether a field has focus. In this representation, MiniLM encodes the node's role, name, and attributes together. When available, a bounding box gives the element's position and size.

The edge set $E$ encodes up to five relations. Parent and child edges represent the two directions of containment, while sibling edges link elements with a common parent. Elements that are far apart in the tree may be close on the screen. When layout information is available, we use bounding boxes to connect nearby elements with spatial edges. We also connect a label to the form control it describes. We match the label's \texttt{for} attribute to the control's \texttt{id} when possible and otherwise use spatial proximity.

To derive training labels, we align nodes by ID before and after the action. We label a surviving node \emph{modify} if its entry changes and \emph{keep} otherwise. For example, a field whose accessible name changes while its ID stays the same counts as modified. A node that disappears receives the label \emph{delete}. For a modified node, the updated entry also tells us which attributes to retain, change, or omit.

\subsection{Action-Conditioned Graph World Model}
\label{sec:method-arch}

\paragraph{Motivation.}
Consider two form panels, each with an ``Edit'' button and a text field. Clicking one button may give focus to the field in its panel while leaving the other field unchanged. The fields can have the same role and name. Their connections to the clicked button help distinguish which field the action will affect.

\paragraph{Action-conditioned message passing.}
The action specifies both an operation and its target. We encode its text, including the target name and any extracted input text, as a vector $e_a$ shared by all nodes. We also learn an embedding $e_{\mathrm{op}}$ for each operation type and add it only at the target node $v_a$. The initial node representation is
\begin{equation}
z_v^{(0)} =
\mathrm{ReLU}\big(W_0[x_v\,;\,e_a]+b_0\big)
+ \mathbf{1}[v=v_a]\,e_{\mathrm{op}} .
\label{eq:action}
\end{equation}
Here $[x_v\,;\,e_a]$ concatenates the node features and the action embedding. The projection $W_0$ and bias $b_0$ are shared across nodes. If the target ID does not match an input node, the indicator is zero everywhere and each node still receives the action text. In the two-panel form, the two \emph{Edit} buttons have identical names. The extra embedding marks which one the agent intends to click.

Each GNN layer combines a node's own representation with messages from its DOM neighbors. With affine biases omitted for readability, the update is
\begin{equation}
    z_v^{(\ell+1)}=\mathrm{LN}\!\Big(z_v^{(\ell)}+\tfrac{1}{d_v}\big(W_s z_v^{(\ell)}+\!\sum_{r}\!\sum_{u\in\mathcal{N}_r(v)}\!g^{r}_{uv}\,W_r z_u^{(\ell)}\big)\Big),
\label{eq:relconv}
\end{equation}
where $W_s$ transforms node $v$ and $W_r$ transforms each incoming neighbor $u\in\mathcal{N}_r(v)$ for relation $r$. A GATv2-style sigmoid gate $g^r_{uv}$ weights each message using the representations at both ends of the edge~\citep{brody2022how}. Even neighbors with identical features can send different messages along parent and sibling edges. We divide the sum by $d_v$, the number of incoming edges plus one, then add it to the previous representation and apply layer normalization ($\mathrm{LN}$). After $L$ layers, information from the marked target can reach nodes up to $L$ edges away.

\paragraph{From node predictions to edits.}
Both heads read the final representation $z_v^{(L)}$ of each node. In the form example, the representation of a text field can now carry information about the button in its panel. The structural head assigns each node a label from Eq.~\eqref{eq:task}. In parallel, the content head uses a separate classifier for each of 26 accessibility attributes. It can omit an attribute, copy its current value, or select a value from that attribute's training vocabulary. For a node labeled \emph{modify}, we combine the predicted attributes with the original ID, role, and accessible name. A field that gains focus receives \texttt{focused:~True}. For \emph{delete}, we copy the original entry to the deletion list. A \emph{keep} label produces no edit.

\subsection{Training and Inference}
\label{sec:method-train}

\paragraph{Training objective.}
The two heads share the GNN but learn from different sets of nodes. Let $\mathcal{B}$ contain all nodes in a training batch. For each node $v$, the structural head predicts a distribution $p_v$ over the three labels in Eq.~\eqref{eq:task}. Given the reference label $y_v$, we minimize the weighted cross-entropy
\begin{equation}
\mathcal{L}_{\mathrm{struct}} =
-\frac{\sum_{v\in\mathcal{B}} w_{y_v}\log p_v(y_v)}
       {\sum_{v\in\mathcal{B}} w_{y_v}} .
\label{eq:struct-loss}
\end{equation}
Most nodes remain unchanged. To give more weight to rare labels, we set $w_c$ proportional to $1/(n_c+1)$, where $n_c$ is the number of training nodes with label $c$. We normalize the class weights to have mean one.

The content head learns from the subset $\mathcal{M}\subseteq\mathcal{B}$ of nodes labeled \emph{modify} that have a reference update. For each of the $K=26$ attributes, it predicts a distribution $q_{vk}$ over the choices for attribute $k$. Let $t_{vk}$ be the target choice. We derive each target by comparing the attribute before and after the action. If the attribute is absent after the action, the target is to omit it. If its value is unchanged, the target is to copy it. For a new value in the attribute vocabulary, we use that value directly. For a value outside that vocabulary, we copy the previous value if present and omit the attribute otherwise.

The content loss averages the cross-entropy over the supervised nodes and their attributes,
\begin{equation}
\mathcal{L}_{\mathrm{content}} =
-\frac{1}{K|\mathcal{M}|}
\sum_{v\in\mathcal{M}}\sum_{k=1}^{K}\log q_{vk}(t_{vk}).
\label{eq:content-loss}
\end{equation}
If $\mathcal{M}$ is empty, we set the content loss to zero. We minimize $\mathcal{L}_{\mathrm{struct}}+\mathcal{L}_{\mathrm{content}}$, so both heads update the shared GNN.

During training, the reference labels determine which nodes provide attribute targets. At inference, both heads run in parallel. Only nodes predicted as \emph{modify} contribute entries to the update list. Using reference labels during training lets the content head learn from a modified node even when the structural head misses it.

\paragraph{Computational cost.}
The GNN makes one pass per candidate action, whether that action changes one node or many. Each layer projects a node once per relation and reuses the result across outgoing edges of that type. Given the graph and text embeddings, message passing costs $O(L(|V|d^2+|E|d))$ for $L$ layers of width $d$ and a fixed set of relations. The first term covers node projections and the second covers weighting and summing messages along edges.

\paragraph{Comparing candidate actions.}
When comparing several actions on a page, we encode the text of each node once. We then batch one copy of the graph per candidate, each with its own action and target. Messages stay within each copy, so each prediction depends only on the page and the corresponding action. In the two-panel form, for example, the structural labels tell the agent which field each button would affect. If the goal is to type in the second panel, the agent can use the predicted attributes to check whether that field would gain focus.
\section{Experiments}
\label{sec:experiments}

We first test how accurately our world model predicts DOM mutations. We then study how a web agent can rank elements on the current page and how it can use the predicted effects of candidate actions to decide where to click.

\subsection{Experimental Setup}
\label{sec:exp-setup}

\paragraph{Datasets.}
Our main benchmark is RLVR-World~\citep{NEURIPS2025_b63a24a1}, a collection of WebArena transitions. Each transition consists of a webpage's accessibility tree, an action, and three lists of DOM edits recording additions, updates, and deletions. We use the official test set to compare with the released world models. We also reserve entire tasks from the training split to evaluate generalization to unseen tasks.

\begin{table*}[t]
\centering
\small
\setlength{\tabcolsep}{2pt}
\begin{tabular*}{0.523\textwidth}[t]{@{}l@{\extracolsep{\fill}}ccc@{}}
\toprule
\multicolumn{4}{@{}l}{\textbf{(a) Official test set}}\\
\addlinespace
& \multicolumn{2}{c}{Structural F1} & Full F1 \\
\cmidrule(lr){2-3}\cmidrule(l){4-4}
Model & All & With edits to existing nodes & All \\
\midrule
RLVR-World (SFT) & 0.759 & 0.707 & 0.499$^\dagger$ \\
RLVR-World (RL) & \textbf{0.847} & 0.820 & \textbf{0.651}$^\dagger$ \\
\textbf{GNN (ours)} & 0.843 & \textbf{0.907} & 0.586\phantom{$^\dagger$} \\
\bottomrule
\end{tabular*}\hfill
\begin{tabular*}{0.435\textwidth}[t]{@{}l@{\extracolsep{\fill}}r@{}}
\toprule
\multicolumn{2}{@{}l}{\textbf{(b) Unseen tasks}}\\
\addlinespace
Model & Structural F1 \\
\addlinespace[1.91pt]
\midrule
Target subtree rule & 0.366 \\
\addlinespace[1.91pt]
Fine-tuned Qwen3-4B & 0.778 \\
\addlinespace[1.91pt]
Transformer (4 layers) & 0.870 \\
\addlinespace[1.91pt]
\textbf{GNN (ours, 8 layers)} & \textbf{0.879} \\
\bottomrule
\end{tabular*}
\caption{DOM mutation prediction on RLVR-World (8-layer GNN for structural F1, 6-layer for full F1). (a) Of 71 transitions, 55 modify or delete existing nodes. Excluding test tasks from training gives the GNN 0.842 structural F1 overall. $^\dagger$Published full F1~\citep{NEURIPS2025_b63a24a1}. (b) All 1,439 transitions from 171 unseen tasks modify or delete existing nodes.}
\label{tab:prediction}
\end{table*}

Mind2Web~\citep{Deng_2023} provides demonstrations on real websites. At each step, the element selected by the demonstrator serves as the target. We evaluate on new tasks from familiar websites, new websites in familiar domains, and new domains. On MiniWoB++~\citep{DBLP:conf/icml/ShiKFHL17,liu2018workflow}, we run the same browser tasks from matched starting states to study how predictions affect an agent's decisions. We also use WebWorldData~\citep{pmlr-v306-xiao26o} to measure recall of affected nodes (Appendix~\ref{app:webworld}) and Online-Mind2Web~\citep{xue2025an} to time element ranking (Appendix~\ref{app:mind}).

\paragraph{Baselines.}
Both RLVR-World experts use DeepSeek-R1-Distill-Qwen-1.5B. We evaluate the checkpoints after supervised fine-tuning (SFT) and after further training with reinforcement learning (RL). To compare node predictions, we convert the experts' edits to node labels. On unseen tasks, we include a rule that marks the target and its descendants as modified, a fine-tuned Qwen3-4B~\citep{yang2025qwen3}, and a Transformer that attends to all nodes without using DOM edges.

\paragraph{Implementation details.}
Since RLVR-World provides no page coordinates, we connect parents and children in both directions and link consecutive siblings. On Mind2Web, we add spatial edges and links between labels and controls. We freeze the \texttt{all-MiniLM-L6-v2} text encoder and train the GNN with Adam. On RLVR-World we encode up to 160 characters per node entry. The action parser distinguishes typing and selection and treats other operations as clicks. We encode up to 60 characters each of the target name and typed text when the parser extracts them.

For node classification, we train an eight-layer GNN with 3.5M parameters. For DOM edit prediction, we train a six-layer GNN with both heads for 30 epochs, excluding all official test tasks. We use batches of 16 transitions and a learning rate of $10^{-3}$ for the two-head model. Both models use a hidden dimension of 256. On the official test, we average the GNN's structural F1 over five training seeds and its full F1 over three (full splits, features, and baseline settings in Appendix~\ref{app:protocol}).

\paragraph{Evaluation Metrics.}
We compute both F1 scores for each transition and average over transitions.
\begin{itemize}
\item Structural F1 measures how well the model identifies modified and deleted nodes. A match requires the correct node ID and label. Two empty sets score one.
\item Full F1 measures how accurately the model predicts the DOM edits, including their content. The RLVR-World scorer counts exact matches within the addition, update, and deletion lists and pools the counts. Matching \texttt{None} entries count once per empty list.
\item Selection accuracy measures how often the model selects the target on Mind2Web. Recall@10 measures how often the GNN ranks it in the top ten.
\item Prediction latency is the median time from receiving the page and actions to returning all predictions.
\item Task success rate is the fraction of MiniWoB++ episodes with full credit (a final raw reward of one).
\end{itemize}

\begin{table*}[t]
\centering
\small
\setlength{\tabcolsep}{2pt}
\begin{tabular*}{\textwidth}{@{}l@{\extracolsep{\fill}}rrr rrccc@{}}
\toprule
 & \multicolumn{3}{c}{\textbf{Direct element selection}} & \multicolumn{5}{c}{\textbf{LLM selection (all candidates $\rightarrow$ top 10 ranked by the GNN)}} \\
\cmidrule(lr){2-4}\cmidrule(l){5-9}
Test split & Steps & MLP & \textbf{GNN (ours)} & Steps & Recall@10 & GPT-4.1 & Gemini 2.5 Flash & Claude Opus 4.6 \\
\midrule
Cross-task & 1,137 & 46.1 & \textbf{50.0} & 838 & 84.5 & 55.3 $\rightarrow$ \textbf{63.2} & 59.8 $\rightarrow$ \textbf{60.7} & \textbf{68.4} $\rightarrow$ 66.3 \\
Cross-website & 906 & 35.9 & \textbf{36.6} & 899 & 74.3 & \textbf{58.8} $\rightarrow$ 56.3 & \textbf{63.5} $\rightarrow$ 55.6 & \textbf{67.5} $\rightarrow$ 58.5 \\
Cross-domain & 3,670 & 29.5 & \textbf{30.2} & 937 & 68.9 & \textbf{58.6} $\rightarrow$ 54.1 & \textbf{61.4} $\rightarrow$ 52.9 & \textbf{70.7} $\rightarrow$ 57.7 \\
\bottomrule
\end{tabular*}
\caption{Mind2Web element selection (\%). The left half reports how often the MLP and GNN select the target directly. On the right, each arrow compares the same LLM's accuracy on all candidates with its accuracy on the ten ranked highest by the GNN. Recall@10 measures how often these ten include the target. The right half evaluates a subset of the steps on the left.}
\label{tab:selection}
\end{table*}

\subsection{DOM Mutation Prediction}
\label{sec:exp-benchmark}

\paragraph{Node classification.}
The structural head assigns each existing node one of the three labels in Eq.~\eqref{eq:task}. On the official test, the GNN achieved a structural F1 of 0.843, close to the RL expert's 0.847 (Table~\ref{tab:prediction}a). We used the same input trees and actions for all three models, excluding one tree with fewer than three nodes.

When an action leaves all existing nodes intact, predicting \emph{keep} everywhere yields a structural F1 of one. To measure how well the models identify affected nodes, we also evaluated the subset where an action modified or deleted at least one node. The GNN achieved the highest structural F1 on this subset, 0.907.

Ten test inputs and their reference edits also appeared in the released training set. After removing every task represented in the official test, we retrained the GNN on the remaining 5,175 transitions. Its mean structural F1 over three seeds was 0.842, close to the original result.

\paragraph{DOM edit prediction.}
The two-head GNN achieved a full F1 of 0.586 (published expert scores: 0.499 and 0.651). Full F1 also rewards generating new nodes and names. The GNN updates attributes of existing nodes and keeps their names. For example, after an OpenStreetMap search, it identified the page title as modified but omitted the query from the new title. This earned credit for the node label alone.

\paragraph{Generalization to unseen tasks.}
For the larger evaluation, we split RLVR-World by task. All steps of a task stayed in the same split, even when they involved different pages or actions. As in the official subset, we evaluated transitions that modified or deleted at least one existing node (Table~\ref{tab:prediction}b).

We fine-tuned Qwen3-4B on the remaining tasks and mapped its generated edits to node labels. We trained the Transformer and the GNN on the same node and action features for 60 epochs and averaged their scores over three seeds. The GNN achieved a structural F1 of 0.879, closely followed by the Transformer. Both outperformed fine-tuned Qwen3-4B and the target subtree rule.

\subsection{Web Element Selection}
\label{sec:exp-elements}

\paragraph{Direct element selection.}
The world model takes a candidate action as input. On Mind2Web, the agent must first choose the target element. We trained a separate two-layer GNN to rank candidates on the current page. Its scoring layer combines each candidate's original features, its representation after message passing, and an embedding of the task and operation.

We compared this GNN with a multilayer perceptron (MLP) that scores each element independently. Each test step included the demonstrated target and up to 79 alternatives. We trained both models for four epochs with cross-entropy over candidates. Each chose its highest-scoring element. Averaged over five seeds, the GNN was more accurate on all three splits, with the largest gain on new tasks from familiar websites (Table~\ref{tab:selection}, left).

\paragraph{Candidate filtering.}
On a subset of these steps, we asked each LLM to choose from the full list or the ten elements ranked highest by the GNN (Table~\ref{tab:selection}, right). In both conditions, the LLM received the task description, the action history, and the type of operation to perform. Only the candidate list differed.

On the cross-task split, filtering reduced the list from 80 elements on average to ten while retaining the target on 84.5\% of steps. GPT-4.1 benefited most, improving from 55.3\% to 63.2\% accuracy. Gemini also improved, while Claude was more accurate with the full list.

On unseen websites and domains, all three LLMs performed better with the full list. If the GNN drops the target, the LLM cannot select it and the step counts as an error. Recall@10 therefore sets an upper bound on selection accuracy (Appendix~\ref{app:mind}). On new domains, this bound was 68.9\%, below Claude's 70.7\% accuracy with all candidates.

\subsection{World Models for Action Selection}
\label{sec:exp-agent}

\begin{table}[ht]
\centering
\small
\setlength{\tabcolsep}{2pt}
\begin{tabular*}{\linewidth}{@{}l@{\extracolsep{\fill}}r@{}}
\toprule
\multicolumn{2}{@{}l}{\textbf{(a) Single-action prediction}} \\
\addlinespace
World model & Latency (ms) \\
\midrule
RLVR-World (RL) & 2,916.8 \\
\textbf{GNN (ours)} & \textbf{16.1} \\

\end{tabular*}\par\smallskip
\begin{tabular*}{\linewidth}{@{\extracolsep{\fill}}lrr@{}}
\midrule
\addlinespace[1.5pt]
\multicolumn{3}{@{}l}{\textbf{(b) GNN latency for candidate clicks on one page}} \\
\addlinespace
Candidates & Total (ms) & Per action (ms) \\
\midrule
1 & 17.0 & 17.0 \\
5 & 39.4 & 7.9 \\
25 & 134.2 & 5.4 \\
\bottomrule
\end{tabular*}
\caption{Median prediction latency on RLVR-World. (a) Both models receive the same 71 page--action pairs. The RL expert generates new and updated node entries and lists deleted nodes. The GNN predicts which existing nodes the action would modify or delete. (b) We vary the number of candidate clicks on 53 inputs with at least 25 clickable elements each.}
\label{tab:latency}
\end{table}

\paragraph{Prediction latency.}
We timed the RL expert and the eight-layer GNN on the same NVIDIA H200, one recorded action at a time (Table~\ref{tab:latency}a; breakdown in Appendix~\ref{app:latency}). With the models already loaded, we measured the time from receiving the serialized page and action to returning a prediction.

The GNN took 16.1 ms per action, including page parsing, text encoding, graph construction, and node classification. The RL expert took about 180 times as long, including tokenization, greedy decoding with a limit of 1,024 tokens, and parsing the generated text.

\paragraph{Multiple candidate actions.}
We next measured how the GNN's latency varies with the number of candidate clicks on one page (Table~\ref{tab:latency}b). For each of 53 inputs, we selected the first 1, 5, or 25 clickable elements in page order. The single click in this experiment targets the first eligible element. The comparison in Table~\ref{tab:latency}a uses the recorded action.

The GNN encodes the page text once and processes the graphs for different clicks in parallel. On these inputs, increasing the batch from one click to 25 reduced the time per candidate from 17.0 to 5.4 ms. The median time for all 25 predictions was 134.2 ms.

\begin{table}[ht]
\centering
\small
\setlength{\tabcolsep}{2pt}
\begin{tabular*}{\columnwidth}{@{}l@{\extracolsep{\fill}}r@{}}
\toprule
World model & Success rate \\
\midrule
None & 36/50 (72\%) \\
RLVR-World (RL) & 32/50 (64\%) \\
\textbf{GNN (ours)} & \textbf{37/50 (74\%)} \\
\bottomrule
\end{tabular*}
\caption{Task success on MiniWoB++. We ran the Qwen3-4B agent from the same 50 starting states with and without predictions for each candidate click.}
\label{tab:action}
\end{table}

\paragraph{Task success rate.}
We tested a Qwen3-4B agent on ten MiniWoB++ tasks with five starting states each and up to eight clicks per episode (Table~\ref{tab:action}; per-task results in Appendix~\ref{app:mini}). At each step, the agent saw the goal, current page, action history, and available clicks. The baseline used this information alone. The other two conditions added predictions from the RL expert or the GNN for each click. We used the eight-layer GNN trained on RLVR-World without further training. After each click, the agent observed the resulting page before choosing again.

In one task, the agent had to expand a section before submitting a form. Without predictions, it submitted immediately. The GNN predicted that submitting would remove the section. With this information, the agent opened the section first and then submitted the form.

\subsection{Ablation Studies}
\label{sec:exp-ablation}

\begin{table}[t]
\centering
\small
\setlength{\tabcolsep}{2pt}
\begin{tabular*}{\linewidth}{@{}l@{\extracolsep{\fill}}r@{}}
\toprule
\multicolumn{2}{@{}l}{\textbf{(a) Training objectives for three GNN variants}} \\
\addlinespace
Model variant & Full F1 \\
\midrule
Direct next-state prediction & 0.591 \\
$+$ Explicit node classification & 0.600 \\
\textbf{$+$ Content loss on modified nodes only} & \textbf{0.612} \\

\end{tabular*}\par\smallskip
\begin{tabular*}{\linewidth}{@{}l@{\extracolsep{\fill}}r@{}}
\midrule
\addlinespace[1.5pt]
\multicolumn{2}{@{}l}{\textbf{(b) Content head of the main model (Table~\ref{tab:prediction}a)}} \\
\addlinespace
Output for modified nodes & Full F1 \\
\midrule
Copy original attributes & 0.481 \\
\textbf{Predict new attributes (ours)} & \textbf{0.586} \\
\bottomrule
\end{tabular*}
\caption{Full F1 on the same RLVR-World test set, averaged over three seeds. (a) The three variants report an update only if at least one of the 26 predicted attributes differs from its original value. (b) The main model reports an update for every node it labels as modified.}
\label{tab:design}
\end{table}

\paragraph{Training objective.}
To test whether separating structure and content prediction helps, we trained three six-layer GNNs on the same 5,175 transitions for 30 epochs (Table~\ref{tab:design}a; further analysis in Appendix~\ref{app:objective}). For each seed, we fixed the inputs, initial weights, and batch order. To match parameter counts, each structural head produced two logits. The direct model used them for survival and deletion. The other models used them for modification and deletion, with the logit for \emph{keep} fixed at zero.

Each variant predicted which nodes survived and their 26 attributes. During training, only changes to these attributes counted as modifications. The first two variants learned attributes from all surviving nodes. We compared the predicted states with the input and scored the resulting edits against all three original reference lists.

Direct prediction can introduce a spurious update whenever it assigns the wrong attribute to an unchanged node. Explicit node classification lets the GNN copy all attributes of nodes labeled \emph{keep}. This raised full F1 from 0.591 to 0.600. Training the content head only on nodes with attribute updates raised it further to 0.612.

\paragraph{Content head at inference.}
The two-head GNN in Table~\ref{tab:prediction}a was trained on the original labels. A change in name alone counts as a modification even if all 26 attributes stay the same. With predicted node labels fixed, predicting attributes raised full F1 from 0.481 to 0.586 (Table~\ref{tab:design}b), matching all 54 representable updates.

\begin{table}[t]
\centering
\small
\setlength{\tabcolsep}{2pt}
\begin{tabular*}{\linewidth}{@{}l@{\extracolsep{\fill}}r@{}}
\toprule
\multicolumn{2}{@{}l}{\textbf{(a) Cross-node interaction}} \\
\addlinespace
Classifier & Structural F1 \\
\midrule
Node-wise MLP & 0.458 \\
Transformer without DOM edges & \textbf{0.750} \\
GNN with DOM edges & 0.733 \\

\end{tabular*}\par\smallskip
\begin{tabular*}{\linewidth}{@{}l@{\extracolsep{\fill}}r@{}}
\midrule
\addlinespace[1.5pt]
\multicolumn{2}{@{}l}{\textbf{(b) DOM edges}} \\
\addlinespace
Edges in the eight-layer GNN & Structural F1 \\
\midrule
No edges & 0.795 \\
Randomly rewired edges & 0.843 \\
\textbf{Original DOM edges (ours)} & \textbf{0.876} \\
\bottomrule
\end{tabular*}
\caption{Node classification on unseen RLVR-World tasks (three seeds). (a) All classifiers receive the same features. The GNN and Transformer have four layers. (b) We retrain the eight-layer GNN with three different edge sets.}
\label{tab:neighbors}
\end{table}

\paragraph{Cross-node interaction.}
We compared three classifiers using each node's role, name, and depth, with the operation embedding added only to the target (Table~\ref{tab:neighbors}a). We trained each classifier for 12 epochs. The node-wise MLP had no way to pass the operation to other nodes. Both the four-layer GNN and the four-layer Transformer outperformed it. The Transformer scored highest, showing that attention can capture useful dependencies without DOM edges.

\paragraph{DOM edges.}
To test whether the choice of neighbors matters, we retrained the same eight-layer GNN with three different edge sets (Table~\ref{tab:neighbors}b; Appendix~\ref{app:edges}). We held the training schedule fixed and used the full node entries and action text throughout. Removing all edges leaves each node with only its own features and the action input. Randomly rewiring the edges allows information to flow between nodes but breaks the original parent, child, and sibling relations.

The GNN performed better with rewired edges than with no edges. Restoring the original DOM neighbors further raised structural F1 from 0.843 to 0.876. Rewiring preserved each node's incoming and outgoing edge counts for every relation. The gain therefore reflects which elements exchanged messages. At five or more edges, eight layers gain 0.038 in class-averaged F1 over two layers (0.676 vs.\ 0.638).

\section{Conclusion}
\label{sec:conclusion}

We reformulated web world modeling as node-level mutation prediction on the DOM. Our GNN learns which elements an action would modify or delete and, in parallel, how the attributes of modified elements would change. With the same GNN architecture, separating these tasks produced more accurate edits to existing nodes than direct next-state prediction. The GNN locates changes in milliseconds, so an agent can compare the likely effects of several actions before choosing one. If the choice depends on the resulting state of a particular element, the agent can also inspect its predicted attributes.

After the agent acts, it can compare the predicted edits with the changes it observes. A model might overlook a change to a form field, for example, or identify the right field but predict the wrong value. Distinguishing these errors at individual DOM nodes could help web agents learn from their own interactions. Extending this framework to newly inserted subtrees and multi-step planning remains future work.

\clearpage
\section*{Acknowledgments}
This work was supported by Beijing Natural Science Foundation (L2602189, QY26135) and the National Natural Science Foundation of China (62461160331).

\noindent\textbf{Use of AI.} We used ChatGPT to polish the manuscript.

\begingroup
\small
\bibliography{webgnn}
\endgroup

\clearpage
\appendix
\twocolumn[{%
\begin{center}
\vspace{0.05in}
{\LARGE\bfseries Technical Appendix}\\[0.45em]
{\large Structural-Content Decoupled Graph Neural Network for Efficient Web Agent World Modeling}
\vspace{0.55em}
\hrule height 0.6pt
\end{center}
\vspace{0.85em}
}]

\section{Implementation and Evaluation Details}\label{app:protocol}

\subsection{Benchmarks, Data Splits, and Metrics}\label{app:splits}

\begin{table*}[t]
\centering
\small
\setlength{\tabcolsep}{5pt}
\begin{tabular*}{\textwidth}{@{}ll@{\extracolsep{\fill}}rrll@{}}
\toprule
Benchmark & Evaluation role & Train & Eval & Graph relations & Primary metric \\
\midrule
RLVR-World (official) & Mutation \& edit prediction & 6,118$^{\dagger}$ & 71 & 3 tree relations & Structural F1, Full F1 \\
RLVR-World (unseen) & Cross-task generalization & 4,324$^{\dagger}$ & 1,439 & 3 tree relations & Structural F1 \\
WebWorldData & Affected-node detection & 8,344 & 2,085 & 3 tree relations & Pooled recall (\%) \\
Mind2Web & Element ranking \& filtering & 6,651 & 5,713$^{\ddagger}$ & All 5 relations & Top-1 acc., Recall@10 \\
Online-Mind2Web & Live-page ranking latency & -- & 39 & All 5 relations & Median latency (ms) \\
MiniWoB++ & Closed-loop action selection & -- & 50 & 3 tree relations & Task success rate \\
\bottomrule
\end{tabular*}
\caption{Overview of benchmarks, sample counts, DOM graph relations, and metrics used across the main paper and appendix. $^{\dagger}$Task-disjoint RLVR-World uses 5,175 training transitions; the Qwen3-4B unseen-task baseline retains 4,473. $^{\ddagger}$Mind2Web LLM filtering uses a 2,674-step subset; Online-Mind2Web counts reachable pages and MiniWoB++ counts zero-shot episodes. On RLVR-World, accessibility trees have a median of 52 nodes (mean 65.9, max 219) and 192 edges in training, and a median of 52 nodes (mean 68.3, max 214) and 196 edges in testing.}
\label{supp:benchmarks}
\end{table*}

Table~\ref{supp:benchmarks} summarizes the six evaluation settings used in the paper. Below we document the exact filtering, splitting, and scoring protocols on RLVR-World; dataset-specific protocols for WebWorldData, Mind2Web, Online-Mind2Web, and MiniWoB++ are detailed alongside their results in Appendices~\ref{app:webworld}, \ref{app:mind}, and~\ref{app:mini}.

\paragraph{RLVR-World official split and overlap check.}
The released RLVR-World dataset contains 6,338 training and 72 official test transitions. Retaining transitions whose input accessibility tree has at least three nodes leaves 6,118 training and 71 test transitions: 55 modify or delete at least one input node, and 16 leave all input nodes unchanged. Because 10 official test transitions also appear verbatim in the training split, our task-overlap check removes all 943 training transitions belonging to any task present in the official test set. The remaining 5,175 task-disjoint transitions train the overlap-check model, the main two-head GNN, all factorization variants in Table~\ref{tab:design}, and the checkpoint deployed in the latency and MiniWoB++ studies.

\paragraph{RLVR-World unseen-task split.}
For the unseen-task evaluation in Table~\ref{tab:prediction}b, we sorted the 636 unique task identifiers in the 6,118 training transitions, shuffled them with a fixed random seed (zero), and held out the first 190 tasks. Of the 1,794 held-out transitions, 1,439 modify or delete at least one input node and span 171 tasks; the remaining 4,324 transitions train the GNN and Transformer models. The fine-tuned Qwen3-4B baseline excludes the exact same 190 held-out tasks from the raw training split, retaining 4,473 training transitions (including 149 small trees with fewer than three nodes), and is evaluated on the identical 1,439 held-out transitions.

\paragraph{Structural F1 and Full F1.}
Structural F1 evaluates change localization over input node IDs. Training and evaluation node labels in \{keep, modify, delete\} are projected from the dataset's Deleted items and Updated items lists back to input node IDs, with delete taking precedence if an ID appears in both lists; generative expert outputs are mapped by the same rule. When neither side marks any input node as modified or deleted, the transition scores 1. Full F1 uses the released RLVR-World scorer to match complete serialized entries across the addition, update, and deletion lists, including entries whose IDs are absent from the input tree. Each empty list contributes a single None sentinel, and exact matches are pooled across all three lists before computing F1. Both metrics are averaged equally across transitions.

Figure~\ref{fig:pipeline} (official test row 54) illustrates the distinction between the two metrics. The GNN marks both modified fields accurately with no false deletions, earning a structural F1 of 1. Under full F1, the reference contains 5 entries (2 additions, 2 updates, and 1 None sentinel for the empty deletion list), whereas the GNN outputs 4 entries (1 None sentinel for additions, 2 matching updates, and 1 matching deletion sentinel), yielding 3 exact matches and full F1 $= 2\times 3/(4+5) = 2/3$.

\subsection{Graph Construction, Features, and Attributes}\label{app:inputs}\label{app:attributes}

\paragraph{DOM graph construction.}
Each webpage is converted into a directed multi-relational graph over up to five edge types: parent, child, sibling, spatial, and label--control. On RLVR-World, MiniWoB++, and WebWorldData, inputs are parsed from accessibility trees without screen coordinates, so graphs use three tree relations: bidirectional parent--child edges from tree structure and bidirectional sibling edges (consecutive siblings on RLVR-World and MiniWoB++; all-pairs siblings under the same parent on WebWorldData). On Mind2Web and Online-Mind2Web, parsed HTML trees provide bounding boxes and richer attributes: sibling edges connect all pairs sharing a parent, spatial edges connect each element with a valid bounding box to its 4 nearest neighbors in normalized box-center Euclidean distance $((x+w/2)/W,\,(y+h/2)/H)$ under a $1280\times 900$ viewport, and label--control edges link each label to its associated form control via exact ``for''--``id'' matching or nearest aligned editable control (distance below 0.6). Offline Mind2Web graphs include reverse edges for spatial and label--control relations, whereas the Online-Mind2Web live-page timer uses directed spatial and label--control edges.

\begin{table*}[t]
\centering
\small
\setlength{\tabcolsep}{6pt}
\begin{tabular*}{\textwidth}{@{}ll@{\extracolsep{\fill}}rrrrrrr@{}}
\toprule
& & \multicolumn{6}{c}{Feature dimensions} & \\
\cmidrule(lr){3-8}
Setting & Ref. & Role / Tag & Text & Tree & BBox & State & Action & Total \\
\midrule
RLVR-World (full) & Tables~\ref{tab:prediction}, \ref{tab:design}, \ref{tab:neighbors}b & 30 & 384 & 1 & -- & 13 & 384 & 812 \\
RLVR-World (base) & Table~\ref{tab:neighbors}a & 30 & 384 & 1 & -- & -- & -- & 415 \\
WebWorldData & Table~\ref{supp:webworld} & 22 & 384 & 1 & 4$^{*}$ & 1$^{*}$ & -- & 412 \\
Mind2Web selector & Table~\ref{tab:selection} & 18 & 384 & 2 & 4 & -- & --$^{\dagger}$ & 408 \\
\bottomrule
\end{tabular*}
\caption{Input feature dimensions across all four experimental settings. All 384-d text and action vectors are L2-normalized embeddings from frozen all-MiniLM-L6-v2. Tree features denote normalized depth (plus child count on Mind2Web); state features denote 12 accessibility flags plus normalized name length on RLVR-World. $^{*}$Constant schema placeholders on WebWorldData. $^{\dagger}$On Mind2Web, a 384-d task query is concatenated at the candidate scoring head rather than inside message passing.}
\label{supp:features}
\end{table*}

\paragraph{Input feature representations and action parsing.}
Table~\ref{supp:features} summarizes input dimensions across all four regimes. On RLVR-World, Eq.~\eqref{eq:action} takes an 812-dimensional input combining 428 node features with a 384-dimensional shared action embedding. The 30-dimensional role one-hot covers 29 common accessibility roles (e.g., link, button, textbox, checkbox, tab, menuitem, StaticText, heading) plus an ``other'' bucket, and the 13 state features combine 12 boolean accessibility flags (e.g., focused, expanded, checked, selected, disabled; mapped to $+1$ for True, $-1$ for False, and $0$ otherwise) with normalized name length capped at 60 characters.

From each RLVR-World prompt, a regular-expression parser extracts the pre-action accessibility tree, target node ID, operation type (click, type, or select, with a fourth reserved slot in $e_{\mathrm{op}}$), and any typed text matched in the action line. For the shared action embedding $e_a$, MiniLM encodes ``click `target'\,'' or ``type `target'\,'' (appending ``text `input'\,'' when typed text is extracted), truncating names and typed text to 60 characters. All MiniLM encodings run in batches of 256 with L2 normalization and an in-memory string cache that avoids re-encoding identical node entries across actions on the same page.

\paragraph{Attribute prediction and serialization.}
Deletions copy the input node entry verbatim. For each node labeled modify, 26 parallel linear heads predict accessibility attributes from the closed vocabulary observed in training, with every head additionally supporting \emph{copy} and \emph{omit}. Representative slots span boolean flags (e.g., focused, disabled, expanded, required, checked, selected), multi-valued ARIA states (e.g., pressed $\in\{\text{false},\text{true},\text{mixed}\}$, hasPopup, invalid, autocomplete, live, level $\in\{1,\dots,6\}$), and dynamic ID references that only copy or omit existing values (describedby, controls, owns, for). Non-absent attributes are serialized in a fixed canonical slot order matching the training references; for example, in Figure~\ref{fig:pipeline} the content head omits focused on ``Title'' and sets focused:~True on ``Body'', while nodes labeled keep emit no edit entry. The complete 26-slot vocabulary, canonical slot order, and 30-role indicator list are provided in \texttt{webgnn/attributes.py} and \texttt{webgnn/features.py} in our released codebase.

\subsection{Architectures, Inference, Compute, and Baselines}\label{app:training}

\paragraph{Message-passing gates and prediction heads.}
In Eq.~\eqref{eq:relconv}, each relational layer uses hidden width $d=256$ and computes edge-specific sigmoid gates
\begin{equation}
g_{uv}^{r} = \sigma\!\Big(a_r^\top\,\mathrm{LeakyReLU}_{0.2}\big([z_v^{(\ell)}\,;\,z_u^{(\ell)}]\big) + b_r\Big),
\label{eq:gate}
\end{equation}
where $a_r\in\mathbb{R}^{2d}$ and $b_r\in\mathbb{R}$ are learned gate parameters for relation $r$. Messages from all incoming neighbors and the transformed self term are divided by $d_v=1+\sum_r|\mathcal{N}_r(v)|$, added to $z_v^{(\ell)}$, and passed through LayerNorm. On top of the final representation $z_v^{(L)}$, the structural head is a two-layer MLP ($256\to 256\to 3$ with ReLU; $256\to 256\to 2$ for the parameter-matched variants in Table~\ref{tab:design}a), and the content head applies 26 parallel linear classifiers over $z_v^{(L)}$ covering the closed attribute vocabulary from Appendix~\ref{app:attributes}. Each layer instantiates all five relation slots for architectural uniformity across benchmarks, yielding 2.40M active parameters out of 3.46M total on RLVR-World's three tree relations.

\begin{algorithm}[t]
\caption{Batched Multi-Candidate Structural Inference}
\label{alg:batched}
\small
\begin{algorithmic}[1]
\REQUIRE Pre-action DOM $G=(V,E)$, actions $\{a_1,\dots,a_K\}$, depth $L$.
\ENSURE Per-candidate node labels $\{\hat y^{(k)}\}_{k=1}^{K}$ (and optional edits).
\STATE Parse $G$ and extract static node features; encode unique node and action strings with frozen MiniLM (reusing cached strings across all $K$ candidates).
\STATE Replicate node features and edge indices $K$ times with disjoint offsets $(k-1)|V|$.
\STATE Initialize node states $z_v^{(0)}$ in each copy $k$ via Eq.~\eqref{eq:action} with action embedding $e_{a_k}$ and target $v_{a_k}$.
\FOR{$\ell = 0$ \TO $L-1$}
  \STATE Run gated relational message passing (Eqs.~\ref{eq:relconv}, \ref{eq:gate}) over all $K|V|$ nodes in one GPU pass.
\ENDFOR
\STATE Predict structural labels $\hat y_v \in \{\text{keep},\text{modify},\text{delete}\}$ for all $K|V|$ nodes in parallel.
\STATE \textit{Optional (two-head model):} evaluate the 26 attribute heads in parallel and use the predicted attributes of modified nodes ($\hat y_v=\text{modify}$) to serialize edits.
\RETURN $\{\hat y^{(k)}\}_{k=1}^{K}$ (and optional edit lists).
\end{algorithmic}
\end{algorithm}

\paragraph{Batched multi-candidate inference.}
Algorithm~\ref{alg:batched} details how WebGNN evaluates $K$ candidate actions on a single webpage without re-encoding page text. Because block-diagonal copies share no cross-copy edges, predictions for each candidate are mathematically identical to independent single-action inference while amortizing MiniLM encoding and GPU launch overhead across all $K$ candidates (reducing structural latency from 17.0\,ms at $K=1$ to 5.4\,ms per click at $K=25$; optional attribute decoding adds a median of 0.99\,ms/action, Appendix~\ref{app:latency}).

\paragraph{Hardware, software, compute, and baseline protocols.}
Table~\ref{supp:config} summarizes the RLVR-World configurations in Tables~\ref{tab:prediction}, \ref{tab:design}, and~\ref{tab:neighbors}. All experiments run on NVIDIA H200 GPUs with frozen all-MiniLM-L6-v2 embeddings and Playwright/Chromium driving MiniWoB++ episodes; GNN and RL-expert runs use PyTorch 2.6 / CUDA 12.4, while Qwen3-4B SFT fine-tuning and the paired attribute-head latency check use PyTorch 2.8 / CUDA 12.6. On RLVR-World, random seeds start at zero and fix NumPy and PyTorch initialization; all models are evaluated at the fixed final epoch without early stopping, and reported cross-seed standard deviations use population std ($\div S$). Training is fast on one H200: one seed of the six-layer two-head GNN (30 epochs on 5,175 transitions) takes 4.2 minutes (250.8 to 256.4\,s across seeds), and one seed of the eight-layer structural GNN (100 epochs) takes 13.4 to 19.1 minutes across seeds (806 to 1,146\,s). All GNN checkpoints occupy under 14\,MB in 32-bit precision (3.46M parameters for the eight-layer backbone and 2.69M for the six-layer two-head model), enabling low-memory co-location alongside an LLM agent. In the 5,175 task-disjoint training transitions, class counts for Eq.~\eqref{eq:struct-loss} are 296,001 keep, 6,059 modify, and 41,791 delete; class weights follow $w_c\propto 1/(n_c+1)$ normalized to unit mean.

Among the Table~\ref{tab:prediction}b baselines, the target subtree rule requires no training and marks the target node and all of its DOM descendants as modify; if the target is absent from the input tree, it predicts keep for all nodes. The edge-free Transformer stacks four encoder layers (width 256, 8 attention heads, feed-forward dimension 512, dropout 0.1) trained with single-graph updates and Adam at learning rate $2\times 10^{-4}$. For the generative baseline, we performed full-parameter supervised fine-tuning of Qwen3-4B-Instruct-2507 in bfloat16 across eight GPUs using DeepSpeed ZeRO-3 (3 epochs, effective batch size 64, learning rate $10^{-5}$, cosine decay with 3\% warmup, maximum context 16,384 tokens) and ran greedy decoding via vLLM up to 4,096 output tokens.

\begin{table*}[t]
\centering
\small
\setlength{\tabcolsep}{6pt}
\begin{tabular*}{\textwidth}{@{}ll@{\extracolsep{\fill}}rrrrrr@{}}
\toprule
& & \multicolumn{2}{c}{Architecture} & \multicolumn{4}{c}{Training schedule} \\
\cmidrule(lr){3-4}\cmidrule(l){5-8}
Model / experimental setting & Ref. & Layers & Params & Train & Batch & Epochs & Seeds \\
\midrule
\multicolumn{8}{@{}l}{\textbf{(a) Official RLVR-World test split (71 test transitions)}} \\
\addlinespace[2pt]
Eight-layer structural GNN (full train) & Table~\ref{tab:prediction}a & 8 & 3.46M & 6,118 & 16 & 100 & 5 \\
Eight-layer structural GNN (task-disjoint) & Table~\ref{tab:prediction}a & 8 & 3.46M & 5,175 & 16 & 100 & 3 \\
Six-layer two-head GNN (full edits) & Table~\ref{tab:design}b & 6 & 2.69M & 5,175 & 16 & 30 & 3 \\
Matched six-layer variants (3 objectives) & Table~\ref{tab:design}a & 6 & 2.69M & 5,175 & 16 & 30 & 3 \\
\midrule
\multicolumn{8}{@{}l}{\textbf{(b) Unseen RLVR-World tasks split (1,439 test transitions)}} \\
\addlinespace[2pt]
Eight-layer structural GNN & Table~\ref{tab:prediction}b & 8 & 3.46M & 4,324 & 32 & 60 & 3 \\
Edge-free Transformer & Table~\ref{tab:prediction}b & 4 & 2.38M & 4,324 & 1 & 60 & 3 \\
Fine-tuned Qwen3-4B-Instruct & Table~\ref{tab:prediction}b & -- & 4.0B & 4,473 & 64 & 3 & 1 \\
Cross-node base models (MLP / Transf.\ / GNN) & Table~\ref{tab:neighbors}a & 2 / 4 / 4 & -- & 4,324 & 1 & 12 & 3 \\
Eight-layer GNN (DOM edge controls) & Table~\ref{tab:neighbors}b & 8 & 3.46M & 4,324 & 16 & 60 & 3 \\
\bottomrule
\end{tabular*}
\caption{Model architectures and training schedules on RLVR-World. Training set and batch sizes count transitions. All GNNs and MLPs use hidden width 256, Adam (learning rate $10^{-3}$, weight decay $10^{-5}$), gradient clipping at 2, and final-epoch evaluation without early stopping. MLP depth counts hidden layers.}
\label{supp:config}
\end{table*}

\section{Extended Mutation Analysis}\label{app:analysis}

\subsection{Official Test Comparison and Overlap Robustness}\label{app:overlap}

To quantify uncertainty on the 71 official test transitions in Table~\ref{tab:prediction}a, we ran paired bootstrap comparisons (10,000 resamples) aligning the five-seed mean per-transition structural F1 of the eight-layer GNN with the RLVR-World experts. On the 55 transitions that modify or delete at least one existing node, the GNN reaches 0.907 structural F1, significantly outperforming the SFT expert (0.707) by $+0.200$ (95\% CI $[+0.094,+0.312]$, $p=0.0004$) and improving over the RL expert (0.820) by $+0.086$. Across all 71 transitions, the GNN (0.843) closely matches the RL expert (0.847) while outperforming the SFT expert (0.759, $+0.085$).

In the task-overlap check, removing all 943 training transitions sharing any task ID with the official test set yields three-seed structural F1 of $0.842\pm 0.027$ overall and $0.911\pm 0.018$ on the 55 changed transitions (virtually matching the $0.913\pm 0.021$ three-seed score on the full 6,118-transition split). Structural localization therefore transfers reliably across disjoint tasks rather than relying on verbatim task memorization.

\subsection{Factorization and Exact Update Recovery}\label{app:objective}\label{app:attributes_fixed}

\begin{table*}[t]
\centering
\small
\setlength{\tabcolsep}{3pt}
\begin{tabular*}{0.63\textwidth}[t]{@{}l@{\extracolsep{\fill}}rrrrr@{}}
\toprule
\multicolumn{6}{@{}l}{\textbf{(a) Exact update recovery across seeds (Table~\ref{tab:design}a)}} \\
\addlinespace[2pt]
& \multicolumn{3}{c}{Exact recall (\%, $n=54$)} & & \\
\cmidrule(lr){2-4}
Model variant & S0 & S1 & S2 & Prec.\ (\%) & Full F1 \\
\midrule
Direct next-state & 90.7 & 88.9 & 83.3 & 79.5 & $0.591 \pm 0.003$ \\
$+$ Node classification & 90.7 & 87.0 & 92.6 & 80.7 & $0.600 \pm 0.018$ \\
$+$ Loss on modified nodes & \textbf{100.0} & \textbf{100.0} & \textbf{100.0} & 81.0 & $\mathbf{0.612 \pm 0.012}$ \\
\bottomrule
\end{tabular*}\hfill
\begin{tabular*}{0.33\textwidth}[t]{@{}l@{\extracolsep{\fill}}rrr@{}}
\toprule
\multicolumn{4}{@{}l}{\textbf{(b) Exact updates recovered per seed}} \\
\addlinespace[2pt]
Attribute & Set & Removed & Total \\
\midrule
focused & 25 & 14 & 39 \\
disabled & 3 & 9 & 12 \\
busy & 0 & 3 & 3 \\
\midrule
Total & 28 & 26 & 54 \\
\bottomrule
\end{tabular*}
\caption{Exact update recovery on the official RLVR-World test set. (a) Per-seed exact recall over the $n=54$ (of 77) input-node updates verbatim-reconstructable under the shared vocabulary (identified independently of model predictions), three-seed mean update precision (exact matches divided by all emitted updates, excluding empty sentinels), and full F1 over all three original reference lists. (b) Breakdown of the 54 updates recovered identically across every seed by both the main two-head GNN and the third variant in (a).}
\label{supp:updates}
\end{table*}

The three six-layer variants in Table~\ref{tab:design}a share 2,688,903 trainable parameters, seed-matched initial weights, and identical batch ordering across 30 epochs (9,720 updates) on the 5,175 task-disjoint transitions. All three matched variants use class weights computed from the projected attribute-only labels (298,145 keep, 3,915 modify, and 41,791 delete), including the binary survival model. Of the 77 reference updates to existing nodes across 39 test transitions, 17 alter only the accessible name while keeping all 26 attributes identical, and 60 change at least one tracked attribute. Within those 60, exactly 54 can match the raw reference string verbatim under our vocabulary and canonical attribute order. The remaining six differ in serialized attribute order (for example, hasPopup preceding expanded), out-of-vocabulary dynamic ID strings (describedby and owns), or a concurrent name edit.

Table~\ref{supp:updates}a shows that restricting the content loss to modified nodes reaches 100.0\% exact recall (54/54) in every seed with 81.0\% mean update precision, compared with 83.3\%--90.7\% recall (79.5\% precision) under direct next-state prediction.

\paragraph{Content head gain and effect of the update emission rule.}
Unlike the Table~\ref{tab:design}a variants, the main two-head model (2,689,160 parameters, Table~\ref{tab:design}b) trains on the original modification labels, including name-only edits, and emits an update for every node labeled modify. Holding its structural predictions fixed, replacing copied attributes with predicted attributes raises full F1 from $0.481 \pm 0.007$ to $0.586 \pm 0.005$ (paired gain $+0.105$, 95\% bootstrap CI $[+0.071,+0.141]$), improving the exact same 32 transitions and leaving 39 unchanged in every seed.

Both the main model and the third variant in Table~\ref{supp:updates}a recover the exact same 54 representable updates in every seed (Table~\ref{supp:updates}b). Keeping the main model's trained weights fixed and applying Table~\ref{tab:design}a's inference rule, which suppresses updates whose 26 predicted attributes match the input, lifts its three-seed full F1 from 0.586 to 0.606 (0.605, 0.594, and 0.619 across seeds), closing 75.6\% of the gap to 0.612.

\subsection{Graph Topology and Multi-Hop Propagation}\label{app:edges}

In Table~\ref{tab:neighbors}a, all three classifiers operate on 415-dimensional base features for 12 epochs, with only the target receiving $e_{\mathrm{op}}$: three-seed structural F1 is $0.458 \pm 0.031$ for the node-wise MLP, $0.750 \pm 0.007$ for the four-layer Transformer, and $0.733 \pm 0.018$ for the four-layer GNN.

In Table~\ref{tab:neighbors}b, every eight-layer GNN receives the full 812-dimensional input for 60 epochs with batches of 16 transitions. Removing all edges yields $0.795 \pm 0.003$. Degree-preserving rewiring shuffles edge sources within each relation while fixing destinations (generated once per run $s$ with seed $1000+s$), maintaining every node's per-relation in-degree and out-degree and reaching $0.843 \pm 0.009$. Restoring the original DOM edges raises structural F1 to $0.876 \pm 0.002$. The separate unseen-task run in Table~\ref{tab:prediction}b uses batches of 32 and achieves $0.879 \pm 0.008$, compared with $0.870 \pm 0.004$ for the four-layer Transformer.

\begin{table}[t]
\centering
\small
\setlength{\tabcolsep}{2pt}
\begin{tabular*}{\columnwidth}{@{}l@{\extracolsep{\fill}}rrrrr@{}}
\toprule
GNN depth & Target & 1 edge & 2 edges & 3--4 edges & 5+ edges \\
\midrule
2 layers & 0.929 & 0.918 & 0.890 & 0.803 & 0.638 \\
4 layers & 0.932 & 0.909 & 0.897 & 0.788 & 0.659 \\
6 layers & \textbf{0.934} & 0.925 & 0.915 & 0.767 & 0.644 \\
\textbf{8 layers} & 0.930 & \textbf{0.931} & \textbf{0.927} & \textbf{0.810} & \textbf{0.676} \\
\midrule
Nodes & 1,337 & 4,244 & 23,293 & 36,691 & 10,093 \\
\bottomrule
\end{tabular*}
\caption{Class-averaged F1 of modify and delete by shortest undirected DOM distance from the target on 1,337 unseen-task transitions. Nodes are pooled within each distance bin, F1 is computed separately for modify and delete, and results are averaged across both classes and three seeds.}
\label{supp:distance}
\end{table}

Table~\ref{supp:distance} groups all 75,658 reachable nodes across the 1,337 unseen-task transitions with a matched target ID by shortest undirected DOM distance from the target. While two layers match eight layers at the target itself (0.929 vs.\ 0.930), eight layers gain 0.036 at two hops and 0.038 at five or more edges while showing lower cross-seed variance at long range in this three-seed evaluation (std 0.006 vs.\ 0.074 for two layers at 5+ edges).

\subsection{Affected-Node Recall on WebWorldData}\label{app:webworld}

We evaluated affected-node recall on WebWorldData to examine how detection scales with the number of elements changed by an action. From 29,333 preprocessed transitions, we randomly sampled 12,000 for tractable MiniLM encoding, retained 10,429 transitions with at least three input nodes and at least one affected node, and split them 80/20 into 8,344 training and 2,085 test examples (14,863 affected nodes in total).

All models in Table~\ref{supp:webworld} use the 412-dimensional features summarized in Table~\ref{supp:features}, trained for 12 epochs with single-graph updates over three seeds. The GNN is a compact three-layer relational model with a single learned click embedding over parent, child, and all-pairs sibling edges. The baselines are a four-layer Transformer (width 256, 8 attention heads, learning rate $2\times 10^{-4}$) and a two-hidden-layer MLP augmented with a target flag and normalized BFS graph distance capped at 8. Following the main evaluation, a node counts as affected if modified or deleted by the action, regardless of mutation subtype.

\begin{table}[t]
\centering
\small
\setlength{\tabcolsep}{2pt}
\begin{tabular*}{\columnwidth}{@{}l@{\extracolsep{\fill}}rrrrr@{}}
\toprule
& \multicolumn{5}{c}{Recall by change-set size (\%)} \\
\cmidrule(l){2-6}
Model & 1--2 & 3--5 & 6--10 & 11+ & All \\
\midrule
MLP + distance & 75.3 & 41.9 & 30.7 & 34.2 & 39.1 \\
Transformer (4L) & 72.4 & 40.1 & 32.1 & \textbf{34.5} & 39.0 \\
\textbf{GNN (3L)} & \textbf{77.6} & \textbf{52.7} & \textbf{46.6} & 34.1 & \textbf{41.5} \\
\midrule
Affected nodes & 1,688 & 1,082 & 1,338 & 10,755 & 14,863 \\
\bottomrule
\end{tabular*}
\caption{WebWorldData affected-node recall (\%) across 2,085 test transitions grouped by change-set size (three seeds). Node counts are pooled within each group.}
\label{supp:webworld}
\end{table}

The three-layer GNN achieves the highest overall pooled recall (41.5\%), outperforming the strongest baseline by 10.8 and 14.5 percentage points on medium-sized updates (3--5 and 6--10 nodes), while matching the baselines on large page-wide refreshes (11+ nodes, which account for 72.4\% of affected nodes).

\section{Web Agent and Runtime Analysis}\label{app:agents}

\subsection{Mind2Web Selection and Online-Mind2Web}\label{app:mind}

\begin{table*}[t]
\centering
\small
\setlength{\tabcolsep}{4pt}
\begin{tabular*}{\textwidth}{@{}l@{\extracolsep{\fill}}rrrrrrrr@{}}
\toprule
& & & \multicolumn{3}{c}{Wrong choices (count)} & \multicolumn{3}{c}{Conditional accuracy (\%)} \\
\cmidrule(lr){4-6}\cmidrule(l){7-9}
Test split & Steps & Target lost & GPT-4.1 & Gemini & Claude & GPT-4.1 & Gemini & Claude \\
\midrule
Cross-task & 838 & 130 & 178 & 199 & 152 & 74.9 & 71.9 & 78.5 \\
Cross-website & 899 & 231 & 162 & 168 & 142 & 75.7 & 74.9 & 78.7 \\
Cross-domain & 937 & 291 & 139 & 150 & 105 & 78.5 & 76.8 & 83.7 \\
\bottomrule
\end{tabular*}
\caption{Stage-wise error decomposition and conditional selection accuracy on Mind2Web when the GNN supplies 10 candidates (Table~\ref{tab:selection}, right). Wrong choices and conditional accuracy are evaluated on steps where the target is retained in the top 10. All three LLMs (GPT-4.1, Gemini 2.5 Flash, and Claude Opus 4.6) choose from the identical shortlist on every step.}
\label{supp:filter}
\end{table*}

\paragraph{Selector design and evaluation splits.}
The Mind2Web element selector in Table~\ref{tab:selection} is a lightweight two-layer GNN (636,673 parameters) compared against a two-hidden-layer candidate MLP (269,057 parameters), both trained for four epochs on 6,651 demonstration steps from 1,009 tasks with Adam (learning rate $10^{-3}$, weight decay $10^{-5}$). Direct selection averages over five seeds, yielding $50.0\pm 0.9\%$, $36.6\pm 1.2\%$, and $30.2\pm 1.0\%$ top-1 accuracy for the GNN versus $46.1\pm 0.8\%$, $35.9\pm 1.0\%$, and $29.5\pm 1.0\%$ for the MLP across cross-task, cross-website, and cross-domain splits. The LLM filtering study uses a fixed GNN checkpoint shared across all LLMs.

Each node uses the 408 features in Table~\ref{supp:features}: 18 HTML tag indicators (e.g., a, button, input, select, textarea, label, div, span, plus an ``other'' bucket), a 384-dimensional MiniLM text embedding over visible text and salient attributes (up to 160 characters), 4 normalized bounding-box coordinates, normalized tree depth (capped at 40), and normalized child count (capped at 30). A 384-dimensional MiniLM query prepends the operation verb (such as ``click'' or ``type into'') to the task description. Graphs include all five edge relations from Appendix~\ref{app:inputs}. For compact ranking, the selector applies two layers of degree-normalized mean aggregation with a shared neighbor projection across edge types, concatenates the final node state with the raw node features and query $[h_v\,;\,x_v\,;\,q]$, and scores each candidate via a two-layer head.

Both halves of Table~\ref{tab:selection} use the same HTML parser, which retains at most 1,200 nodes and 80 shuffled candidates including the target, discarding steps without a valid target in the parsed tree. Direct selection evaluates all 1,339, 1,019, and 4,060 raw test steps (leaving 1,137, 906, and 3,670 usable steps). To bound external API cost, the LLM filtering study takes the first 1,009 raw steps per split under the identical parser, leaving 838, 899, and 937 usable steps. Each LLM decodes at temperature zero from either the full list or the renumbered top-10 shortlist (prompt in Figure~\ref{fig:prompts}a), defaulting to index 0 if the reply omits a valid index.

\paragraph{Stage-wise errors and conditional accuracy.}
Table~\ref{supp:filter} separates first-stage candidate filtering from downstream LLM selection. Whenever the target is retained in the top 10, all three LLMs achieve high conditional accuracy across every split (71.9\% to 83.7\%, reaching 83.7\% for Claude Opus 4.6 on unseen domains). On cross-task, where Recall@10 reaches 84.5\%, filtering improves selection accuracy for GPT-4.1 and Gemini (Table~\ref{tab:selection}); on cross-domain, lower Recall@10 (68.9\%) bounds shortlist accuracy for the strongest full-list picker.

\paragraph{Live-page ranking time on Online-Mind2Web.}
To gauge live-page ranking latency at eight-layer depth, we separately timed an eight-layer relational selector across 39 reachable Online-Mind2Web start pages containing at least three text-bearing interactive elements (66 to 1,242 nodes; median 183, mean 259.6; mean 51.7 candidates, median 60, capped at 60). Timing begins after page load and DOM extraction and includes GPU MiniLM node encoding, graph construction, and a single forward pass over all candidates, with the query embedding cached across five repeated calls per page. Per-page median ranking time has a median of 31.4\,ms across the 39 pages (min 14.2\,ms, mean 57.2\,ms, p90 99.1\,ms).

\subsection{End-to-End Prediction Latency Breakdown}\label{app:latency}

\begin{table*}[t]
\centering
\small
\setlength{\tabcolsep}{3pt}
\begin{tabular*}{0.57\textwidth}[t]{@{}l@{\extracolsep{\fill}}rrrr@{}}
\toprule
\multicolumn{5}{@{}l}{\textbf{(a) End-to-end latency (ms)}} \\
\addlinespace
Configuration & Median & Mean & p90 & p95 \\
\midrule
RL expert (single action) & 2,916.8 & 4,793.9 & 10,546.5 & 13,188.4 \\
GNN 8L, uncached text & 16.1 & 18.2 & 26.7 & 28.0 \\
GNN 8L, cached text & 5.5 & 5.9 & 7.5 & 8.4 \\
\midrule
GNN batch: 1 click & 17.0 & 19.3 & 28.4 & 31.8 \\
GNN batch: 5 clicks & 39.4 & 42.0 & 53.1 & 57.6 \\
GNN batch: 25 clicks & 134.2 & 146.7 & 190.6 & 204.2 \\
\bottomrule
\end{tabular*}\hfill
\begin{tabular*}{0.39\textwidth}[t]{@{}l@{\extracolsep{\fill}}rr@{}}
\toprule
\multicolumn{3}{@{}l}{\textbf{(b) GNN single-action stages (ms)}} \\
\addlinespace
Pipeline stage & Median & Mean \\
\midrule
Tree parsing & 0.12 & 0.17 \\
MiniLM text encoding & 10.86 & 12.31 \\
Node features \& edges & 1.12 & 1.39 \\
Tensor transfer & 0.45 & 0.48 \\
GNN forward (8 layers) & 3.83 & 4.13 \\
Output serialization & 0.10 & 0.11 \\
\bottomrule
\end{tabular*}
\caption{Latency measurements on an NVIDIA H200 (PyTorch 2.6, CUDA 12.4) expanding Table~\ref{tab:latency}. (a) Single recorded actions use 71 transitions (3 GNN repeats, 1 RL expert pass); multi-click batches use 53 inputs with at least 25 clickable elements. (b) Stage diagnostics measured separately on the 213 uncached single-action GNN calls.}
\label{supp:latency}
\end{table*}

Both models in Table~\ref{tab:latency} run pre-loaded on an NVIDIA H200 (PyTorch 2.6, CUDA 12.4) with GPU synchronization around each request. The RL expert runs under Hugging Face Transformers in bfloat16 with greedy decoding (7,000-token input limit with zero truncations; 1,024-token output limit reached on 5 of 71 inputs). Uncached single-action calls and multi-click batches start with an empty text cache, whereas cached calls reuse previously computed node and action embeddings.

Table~\ref{supp:latency}a shows that autoregressive decoding creates a long-tailed latency distribution: the RL expert reaches a p90 of 10,546.5\,ms, nearly 395 times the GNN's 26.7\,ms p90. The stage breakdown in Table~\ref{supp:latency}b shows that one-time MiniLM text encoding accounts for roughly two-thirds of uncached GNN latency (10.86\,ms median vs.\ 3.83\,ms for eight layers of message passing). Caching text reduces single-action latency to 5.5\,ms, and amortizing page encoding across 25 candidate clicks reduces per-action cost from 17.0\,ms to 5.4\,ms.

\paragraph{Cost of predicting and serializing attributes.}
To measure attribute prediction and serialization overhead on the eight-layer backbone, we froze the eight-layer GNN checkpoint and trained 26 attribute classifiers on all 6,059 modified training nodes (30 epochs, optimizer settings from Appendix~\ref{app:training}). In a paired H200 benchmark (PyTorch 2.8, CUDA 12.6), we timed alternating label-only and full-edit calls three times per transition (213 pairs). Structural labels matched in all 213 pairs, with medians of 15.80\,ms and 16.79\,ms, yielding a median paired overhead of 0.99\,ms per action.

\subsection{Closed-Loop Click Selection on MiniWoB++}\label{app:mini}

The latency benchmark and browser study share the same seed-0 checkpoint from a separate eight-layer run trained on the 5,175 task-disjoint RLVR-World transitions and applied zero-shot to MiniWoB++. On each of ten tasks, Qwen3-4B-Instruct-2507 ran from five matched starting states (seeds 1000--1004) with verified identical goal text and initial task-area HTML across conditions. At each step, the agent saw the goal, action history, current accessibility tree, and up to 25 clickable elements in tree order (prompt in Figure~\ref{fig:prompts}b). Forecast arms appended up to 15 predicted changes per click (plus a count of omitted changes), with the RL expert capped at 2,048 tokens per candidate. The agent returned a single action index via greedy decoding (48-token cap), observed the real post-click page, and stopped upon termination or after eight clicks. Zero invalid-index or formatting errors occurred across all 150 episodes.

\begin{table}[t]
\centering
\small
\setlength{\tabcolsep}{2pt}
\begin{tabular*}{\columnwidth}{@{}l@{\extracolsep{\fill}}rrr@{}}
\toprule
Task & No forecast & RL expert & \textbf{GNN} \\
\midrule
click-button & 5 & 5 & 5 \\
click-checkboxes & 5 & 5 & 5 \\
click-checkboxes-soft & 2 & 0 & 3 \\
click-collapsible & 1 & 0 & 2 \\
click-collapsible-2 & 3 & 3 & 3 \\
click-link & 5 & 5 & 5 \\
click-menu & 1 & 1 & 1 \\
click-tab & 5 & 5 & 5 \\
click-tab-2 & 4 & 4 & 4 \\
navigate-tree & 5 & 4 & 4 \\
\midrule
Total (50 episodes) & 36 & 32 & \textbf{37} \\
\bottomrule
\end{tabular*}
\caption{MiniWoB++ successes out of five matched starting states per task and condition (final raw reward equal to 1).}
\label{supp:tasks}
\end{table}

Across the 10 tasks in Table~\ref{supp:tasks}, the GNN matches or outperforms both baselines on 9 of 10 tasks and achieves the highest overall success rate (37/50 vs.\ 36/50 without forecasts and 32/50 with the RL expert). Outcomes agree across all three conditions on 43 of 50 starts and diverge on 7: the GNN adds two successes on multi-step structural tasks (click-collapsible 1002 and click-checkboxes-soft 1002) and trails the no-forecast baseline on only one start (navigate-tree 1002, eight-click limit), while avoiding the four additional failures observed under the RL expert.

\begin{figure*}[t]
\centering
\begin{minipage}[t]{0.488\textwidth}
\begin{tcolorbox}[
  colback=promptbg,
  colframe=promptborder,
  colbacktitle=promptborder,
  coltitle=white,
  fonttitle=\small\bfseries,
  title={(a) Mind2Web Element Selection (Table~\ref*{tab:selection}, right)},
  arc=2pt,
  boxrule=0.6pt,
  left=6pt, right=6pt, top=5pt, bottom=5pt,
  toptitle=3pt, bottomtitle=3pt,
  equal height group=promptboxes
]
\footnotesize\raggedright\setlength{\parskip}{2.5pt}
You are a web agent. Task: ``$\langle\mathrm{task}\rangle$''\par
$\langle\mathrm{optional\ history}\rangle$\par
You must perform a $\langle\mathrm{operation}\rangle$ on exactly one of these candidate elements:\par
$\langle\mathrm{candidates}\rangle$\par
Which index is the correct target for the NEXT action? Reply ONLY JSON: \texttt{\{"idx": <index>\}}.\par
\vspace{4pt}
{\color{promptborder!35}\hrule height 0.4pt}
\vspace{3pt}
{\scriptsize\color{promptsub}\textbf{Fields:} Prior steps appear under ``Already completed these actions (in order):'' and are omitted at step~1. Candidates are zero-indexed and truncated to 240 characters.}
\end{tcolorbox}
\end{minipage}\hfill
\begin{minipage}[t]{0.488\textwidth}
\begin{tcolorbox}[
  colback=promptbg,
  colframe=promptborder,
  colbacktitle=promptborder,
  coltitle=white,
  fonttitle=\small\bfseries,
  title={(b) MiniWoB++ Click Selection (Table~\ref*{tab:action})},
  arc=2pt,
  boxrule=0.6pt,
  left=6pt, right=6pt, top=5pt, bottom=5pt,
  toptitle=3pt, bottomtitle=3pt,
  equal height group=promptboxes
]
\footnotesize\raggedright\setlength{\parskip}{2pt}
You control a web browser. Goal: $\langle\mathrm{goal}\rangle$\par
Choose one available click action that advances this goal. Account for actions already done.\par
Actions already done: $\langle\mathrm{history}\rangle$\par
Current page: $\langle\mathrm{accessibility\ tree}\rangle$\par
Available click actions: $\langle\mathrm{actions}\rangle$\par
$\langle\mathrm{optional\ forecasts}\rangle$\par
Reply ONLY with JSON \texttt{\{"index": n\}}, where n is an available action index.\par
\vspace{4pt}
{\color{promptborder!35}\hrule height 0.4pt}
\vspace{3pt}
{\scriptsize\color{promptsub}\textbf{Fields:} Forecast arms append ``Predicted effects of each candidate on $\langle\mathrm{scope}\rangle$ (model estimates):'' (up to 15 changes/click); $\langle\mathrm{scope}\rangle$ is ``existing page nodes'' (GNN) or ``the page'' (RL expert).}
\end{tcolorbox}
\end{minipage}
\caption{Prompt templates used in the Mind2Web and MiniWoB++ LLM agent evaluations. Angle-bracketed placeholders denote task-specific inputs supplied at each step.}
\label{fig:prompts}
\end{figure*}

\paragraph{Qualitative case studies.}
In click-collapsible (seed 1002), both baselines immediately click ``Submit'' (raw reward $-1$), whereas the GNN predicts that clicking ``Section \#37'' modifies only that tab while ``Submit'' deletes the tablist and section (7 deletions), guiding the agent to expand first and submit on step 2 (reward 1.0). In click-checkboxes-soft (seed 1002), all arms select the four matching words (hate, joyful, peaceful, furious) in steps 1--4; both baselines then click the two unrelated boxes (sinful, brave) before submitting at step 7 (reward 0.333), whereas the GNN-guided agent submits immediately at step 5 (reward 1.0) after inspecting the predicted effects of ``Submit'' (18 changes) alongside the remaining toggles.

\section{Prompt Templates and Forecast Format}\label{app:prompts}

\paragraph{Agent prompt templates.}
Figure~\ref{fig:prompts} shows the exact prompt templates for Mind2Web (temperature zero; default index 0 on parse failure) and MiniWoB++ (greedy decoding, 48-token cap; zero formatting errors across 150 episodes).

\paragraph{Forecast serialization example.}
In MiniWoB++, each candidate click $i$ is serialized as ``Action $i$: change$_1$; change$_2$; $\dots$'' with entries ``modify: [id] role `name'\,'' or ``delete: [id] role `name'\,'' (unchanged candidates emit ``existing nodes stay unchanged''; lists over 15 changes append ``; $m$ more changes''). On step 1 of click-collapsible (seed 1002), the GNN supplies this abbreviated contrast inside the prompt:

\begin{tcolorbox}[
  colback=promptbg,
  colframe=promptborder!70,
  arc=2pt,
  boxrule=0.5pt,
  left=5pt, right=5pt, top=4pt, bottom=4pt,
  before skip=5pt, after skip=5pt
]
\scriptsize\raggedright\setlength{\parskip}{2pt}
\textbf{Action 0 (tab ``Section \#37''):} modify: [26] tab `Section \#37' expanded: False selected: False.\par
\textbf{Action 2 (button ``Submit''):} delete: [15] tablist; delete: [26] tab `Section \#37'; delete: [44] StaticText `Section \#37'; delete: [29] tab `Submit'; delete: [31] LineBreak; delete: [32] button `Submit'; delete: [46] StaticText `Submit'.
\end{tcolorbox}

\section{Limitations and Broader Impact}\label{app:limitations}

\subsection{Limitations and Failure Modes}

Four technical limitations bound our current framework:

\paragraph{Existing-node scope and inserted subtrees.}
Both heads operate strictly over pre-action nodes $V$, leaving the addition list empty; newly injected subtrees (modals, fetched results, or expanded menus) cannot be generated by node classification alone (e.g., the two added nodes in Figure~\ref{fig:pipeline}).

\paragraph{Non-DOM visual rendering.}
Because WebGNN reads the accessibility tree or HTML DOM, updates confined to canvas/WebGL surfaces, CSS-only transitions, or non-semantic overlays lie outside its input.

\paragraph{Closed attribute vocabulary and open text edits.}
The 26 parallel heads predict a finite training vocabulary in canonical slot order; open-ended text rewrites, unseen ARIA IDs (describedby, owns), and non-canonical attribute orders cannot be reproduced verbatim (the 17 name-only and 6 remaining updates in Appendix~\ref{app:objective}).

\paragraph{Cross-domain recall and single-step horizon.}
In Mind2Web filtering, Recall@10 drops under website and domain shift (74.3\% and 68.9\%, Table~\ref{tab:selection}), capping shortlist accuracy. Our browser study also evaluates single-step lookahead rather than multi-step rollouts.

\subsection{Future Work}

Natural extensions include:
\begin{itemize}
\item \textbf{Hybrid structural--generative modeling:} invoking a lightweight decoder selectively when the structural head detects container mutations that spawn new subtrees or free-text edits.
\item \textbf{Multimodal vision--DOM graphs:} fusing cropped visual embeddings with DOM features to cover layout and canvas rendering.
\item \textbf{Cross-domain pre-training:} scaling query-conditioned relational selectors across broader web corpora to raise zero-shot Recall@10.
\item \textbf{Multi-step search and online adaptation:} applying batched lookahead (5.4\,ms/candidate at batch 25) inside tree search, and using post-action node residuals for online adaptation.
\end{itemize}

\subsection{Broader Impact and Safe Deployment}

Live web agents can trigger unintended side effects such as discarding form state or submitting prematurely. Fast pre-execution world modeling helps detect destructive DOM consequences (e.g., page-clearing clicks in MiniWoB++) before acting. Because predictions remain model estimates and cannot capture server-side effects absent from the DOM, practical deployments should pair lookahead with sandboxing and user confirmation on high-stakes actions.

\end{document}